%% file: paper_template.tex
\documentclass[conference]{IEEEtran}
\usepackage[T1]{fontenc}
\usepackage{times}
\usepackage{microtype}
\usepackage[numbers]{natbib}
\usepackage{amsmath,amssymb,booktabs,graphicx}
\usepackage{float}
\usepackage{needspace}
\usepackage[normalem]{ulem}
\usepackage[bookmarks=true,hidelinks]{hyperref}
\usepackage[nameinlink,capitalize]{cleveref}
\input{fig/figures_preamble}

\hypersetup{pdfauthor={Xiantao Lin, Zejian Kang, Zekai Chen, Zhao Shu, Fan Zhang, Xiangru Huang},pdftitle={EquiModel: Gentle Object Placement through Local Equilibrium Identification},pdfsubject={},pdfkeywords={}}
\newcommand{\R}{\mathbb{R}}
\begin{document}
\flushbottom
\setlength{\abovecaptionskip}{2pt}
\setlength{\textfloatsep}{6pt plus 2pt minus 1pt}
\setlength{\dbltextfloatsep}{6pt plus 2pt minus 1pt}
\setlength{\dblfloatsep}{6pt plus 2pt minus 1pt}
\title{EquiModel: Gentle Object Placement through\\Local Equilibrium Identification}
\author{\IEEEauthorblockN{Xiantao Lin\textsuperscript{1,2,*}\quad
  Zejian Kang\textsuperscript{3,4,*}\quad
  Zekai Chen\textsuperscript{5}\quad
  Zhao Shu\textsuperscript{6}\quad
  Fan Zhang\textsuperscript{7}\quad
  Xiangru Huang\textsuperscript{3,\textdagger}}
  \IEEEauthorblockA{\small\textsuperscript{1}Southwest Jiaotong University\quad
    \textsuperscript{2}University of Leeds\quad \textsuperscript{3}Westlake University\quad
    \textsuperscript{4}Zhejiang University\\
    \small\textsuperscript{5}Beijing Institute of Technology\quad \textsuperscript{6}Waseda University\quad
    \textsuperscript{7}China University of Mining and Technology, Xuzhou\\[2pt]
    \small\textsuperscript{*}Equal contribution.\qquad
    \textsuperscript{\textdagger}Corresponding author: \href{mailto:huangxiangru@westlake.edu.cn}{huangxiangru@westlake.edu.cn}.}}
\IEEEoverridecommandlockouts
\makeatletter
\IEEEaftertitletext{%
  \begin{minipage}{\textwidth}
    \centering
    \vspace*{-16pt}\includegraphics[trim=36bp 18bp 12bp 10bp,clip,width=.88\linewidth]{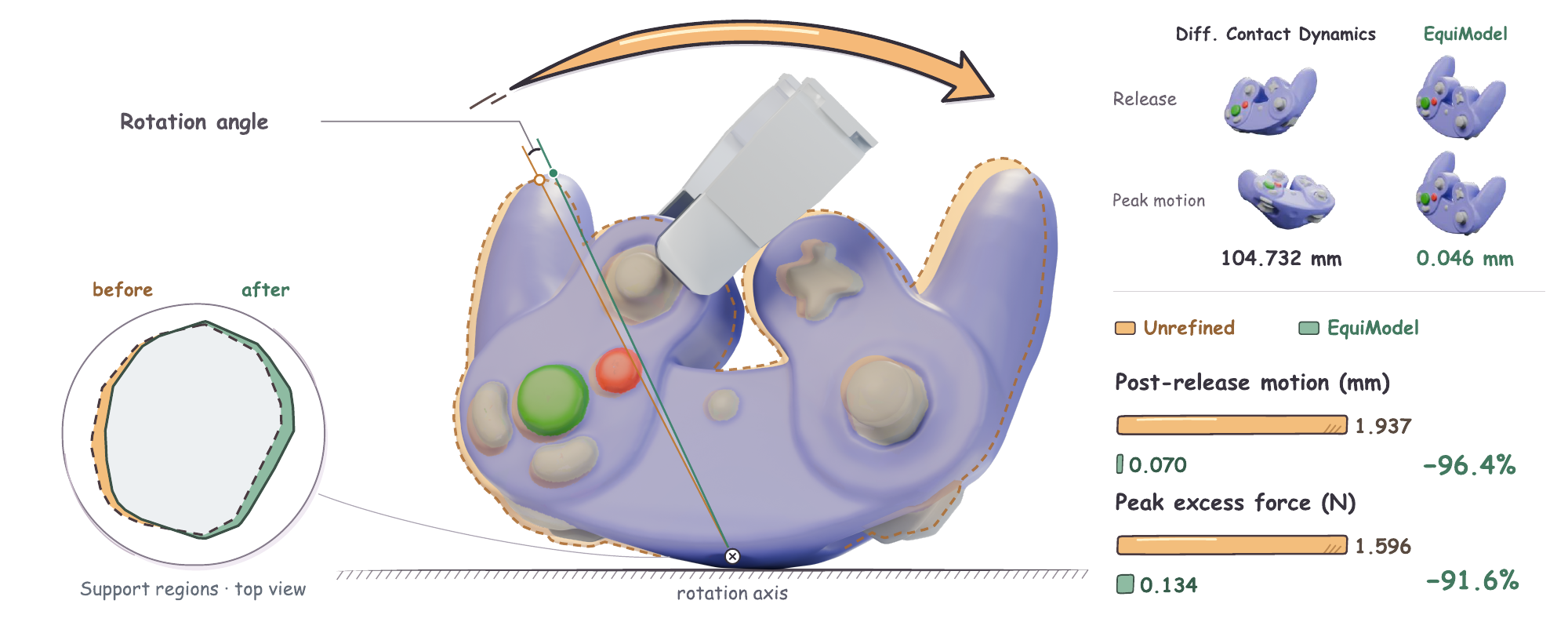}\par\vspace{-4pt}
    \def\@captype{figure}%
    \caption{EquiModel refines the grasped gamepad's pose before release (orange outline: initial pose). Upper right: release and peak-displacement poses on a representative gamepad start comparing Diff. Contact Dynamics and EquiModel. Bars show mean outcomes across 900 paired starts on 30 objects. Unrefined denotes EquiModel with contact refinement disabled.}
    \label{fig:teaser}
  \end{minipage}\par}
\makeatother
\maketitle
\input{sec/0_abstract}
\IEEEpeerreviewmaketitle
\input{sec/1_intro}
\input{sec/2_related}
\input{sec/3_method}
\input{sec/4_experiments}

\input{sec/5_conclusion}
\par\pagebreak
\clearpage
\raggedbottom
\bibliographystyle{plainnat}
\bibliography{references}
\end{document}

%% file: fig/figures_preamble.tex
\usepackage{tikz}
\usetikzlibrary{positioning,arrows.meta,fit,calc,backgrounds,decorations.pathreplacing,shapes.geometric}

\definecolor{bpOurs}{RGB}{0,114,178}      
\definecolor{bpPrior}{RGB}{213,94,0}      
\definecolor{bpData}{RGB}{0,158,115}      
\definecolor{bpAccent}{RGB}{230,159,0}    
\definecolor{bpGray}{RGB}{110,110,110}    
\definecolor{bpLight}{RGB}{238,238,238}   
\colorlet{bpOursFill}{bpOurs!18}
\colorlet{bpPriorFill}{bpPrior!15}
\colorlet{bpDataFill}{bpData!15}

\tikzset{
  bp/base/.style   ={draw=black!70, line width=0.5pt, rounded corners=2pt, align=center,
                     font=\sffamily\scriptsize, minimum height=0.6cm, inner sep=3pt},
  bp/module/.style ={bp/base, fill=white},
  bp/frozen/.style ={bp/base, fill=bpLight, draw=bpGray, text=black!80},
  bp/ours/.style   ={bp/base, fill=bpOursFill, draw=bpOurs, line width=0.7pt},
  bp/prior/.style  ={bp/base, fill=bpPriorFill, draw=bpPrior},
  bp/data/.style   ={bp/base, fill=bpDataFill, draw=bpData},
  bp/todo/.style   ={bp/base, dashed, draw=bpGray, text=bpGray},
  bp/flow/.style   ={-{Latex[length=1.6mm]}, line width=0.6pt, black!75},
  bp/note/.style   ={font=\sffamily\tiny, text=bpGray, align=center},
  bp/panel/.style  ={font=\sffamily\footnotesize\bfseries, anchor=west},
  bp/frame/.style  ={draw=black!70, fill=white, line width=0.4pt},
}



%% file: sec/0_abstract.tex
\begin{abstract}
\looseness=-1
Gentle placement is central to manipulation, yet setting down unfamiliar rigid objects stably remains difficult. Conventional methods plan resting poses from estimated shape and mass or refine contact geometry from feedback. However, depth and center-of-mass errors can distort predictions of load-bearing contacts, while a closed gripper masks imbalance with stabilizing torque until opening. This gap between geometry and contact mechanics leaves objects prone to rolling or tipping. We introduce \textbf{EquiModel}, which closes this gap by selecting an initial support from estimated shape and center of mass and identifying local equilibria directly under load. During weight transfer, small tilts at matched normal loads reveal restoring curvature and cross-axis coupling in the holding-moment response. EquiModel fits a symmetric, coupled two-axis model to this response and refits it after each bounded correction as contacts shift. In a MuJoCo evaluation across 900 fixed starts on 30 objects, it completes every placement, averaging 0.134~N peak excess force and 0.070~mm post-release shell displacement. It achieves higher completion and lower measured means on both outcomes than five adapted baselines.
\end{abstract}

%% file: sec/1_intro.tex
\section{Introduction}
\label{sec:intro}
\begingroup\baselineskip=11.25pt\relax
Reliable manipulation in homes, kitchens, and workshops requires robots not only to grasp utensils, hand tools, and fragile parts, but also to place them gently and stably~\cite{li2025differentiable,ota2024}. Gentle placement requires transferring an unfamiliar rigid object onto a surface softly enough to limit impact and leaving it balanced enough not to tip or roll after release. Since the object's shape and mass distribution are unknown, stable resting poses cannot be determined in advance. Moreover, a closed gripper can hold even an unbalanced object upright, and instability thus becomes apparent only once the fingers open.\par\endgroup

Conventional approaches address this problem through geometry. Pre-contact planners select robust contacts~\cite{nadeau2025stable}, score placeability from partial point clouds~\cite{wingender2026placeability}, or compute resting states~\cite{baktash2025rest}, yet small errors in depth or center of mass (COM) can shift the predicted load-bearing points on curved tools. Contact-feedback methods seek to correct these errors, either by estimating contact patches~\cite{ota2024} or by refining geometry from wrench residuals~\cite{li2025differentiable}. In both cases, however, stability is inferred indirectly from estimated geometry rather than tested under load. Residual errors in shape, COM, or contact modeling can therefore misidentify the load-bearing support, and neither approach verifies whether the surface alone holds the object.

\begin{figure*}[t]
\centering
\input{fig/overview}\par\vspace{-5pt}
\caption{\textbf{EquiModel solves for local equilibrium under load through contact feedback.} Geometry and estimated COM select an accessible initial support. At matched loads, wrist moments guide a tilt correction, and the measured response updates the model for the next step.}
\label{fig:overview}
\end{figure*}
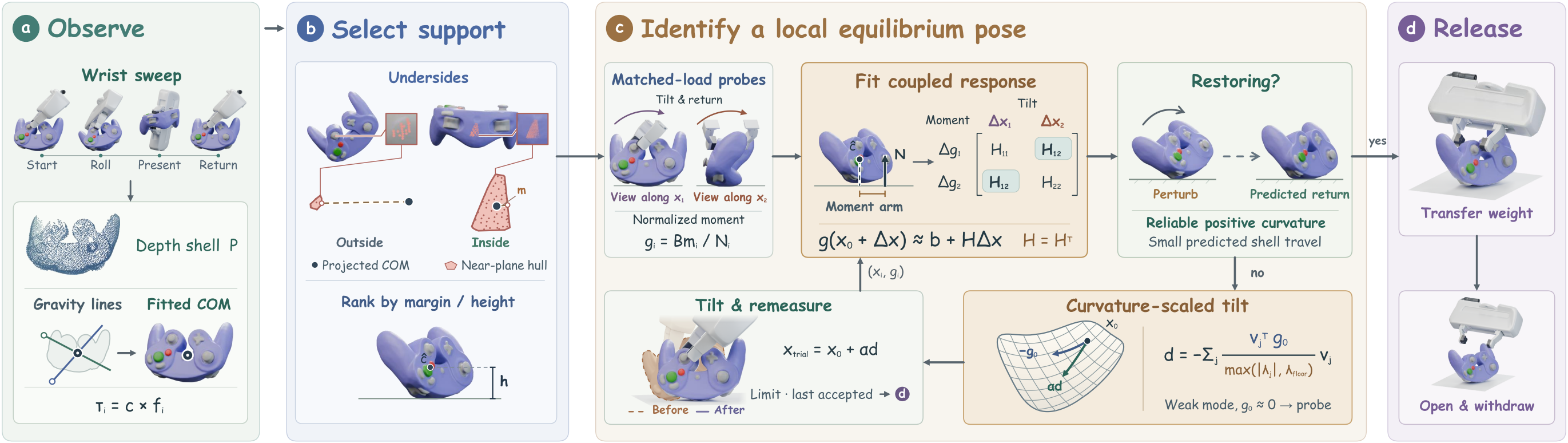

Alternatively, support can be verified directly under load through wrist wrenches, without reconstructing contact geometry. Yet a single static measurement cannot settle whether a pose is stable. An object balanced unstably on an edge can require zero holding moment just as a stable one does. Local stability is instead governed by how the holding moment responds to small tilts. Matching the normal load across tilts limits the effect of weight transfer, so the moment response reveals whether contact restores the pose and how tilting about one axis affects the other. Because each correction can bring new regions into load-bearing contact, the local response can change with the pose, motivating an update after each correction.

To address these challenges, we introduce \textbf{EquiModel} (\cref{fig:overview}), a placement framework that pairs geometric initialization with equilibrium identification under load. Rather than relying on geometry to guarantee stability, EquiModel uses shape and COM estimates from wrist rotations to establish a feasible starting support. Once the table bears load, EquiModel captures the local tilt response by fitting a symmetric, coupled two-axis model to holding moments measured across small tilts at matched normal loads. This local model guides each bounded correction and is refitted from each achieved tilt and measured moment, allowing the robot to track shifting contacts toward a restoring equilibrium.

Our contributions are threefold.
\textbf{\textit{\uline{(1) Matched-Load Equilibrium Model.}}} We model local stability through a symmetric, coupled two-axis response to small tilts at matched normal loads, separating restoring support from unstable balance without reconstructing contact geometry.
\textbf{\textit{\uline{(2) Closed-Loop Refinement.}}} We develop an iterative solver that refits this local model from each achieved tilt and holding moment as contacts shift, assessing convergence from predicted shell travel and restoring curvature.
\textbf{\textit{\uline{(3) Empirical Validation.}}} Across 900 verified starts on 30 objects with withheld reference placements below 0.1~N peak excess force and 0.1~mm shell displacement, EquiModel completes every placement with 0.134~N mean peak excess force and 0.070~mm mean shell displacement, outperforming five adapted baselines (\cref{tab:main}) and reducing mean post-release motion from 1.894~mm with a single model update to 0.070~mm (\cref{tab:ablation}).

%% file: fig/overview.tex
\includegraphics[trim=10bp 10bp 10bp 10bp,clip,width=\linewidth]{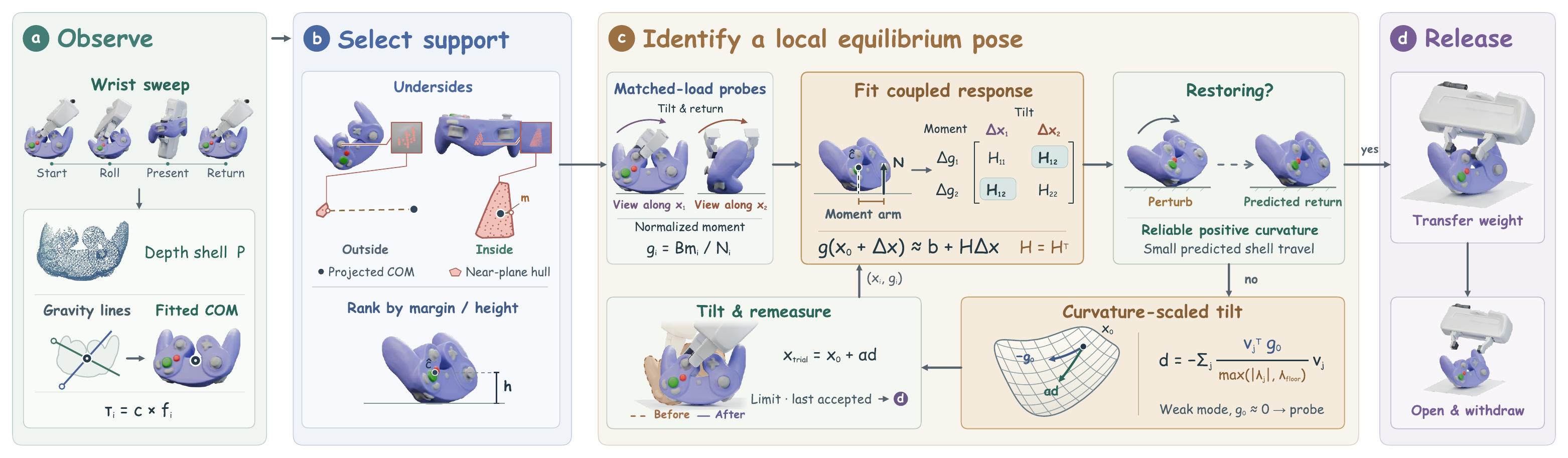}

%% file: sec/2_related.tex
\section{Related Work}
\label{sec:related}

\textbf{Placement from geometry.} Geometric approaches characterize static support by selecting robust contacts~\cite{nadeau2025stable}, scoring placeability on partial point clouds~\cite{wingender2026placeability}, or computing resting states through support functions~\cite{baktash2025rest}. Learning-based methods such as AnyPlace~\cite{zhao2025} predict diverse placements from synthetic training data. Rather than relying solely on pre-contact geometry, EquiModel uses geometric selection only as an initialization and refines the pose from the support response measured during weight transfer.

\textbf{Contact identification and control.} Several works combine visual or tactile sensing with contact measurements. HPS~\cite{nadeau2023parts} pairs visual part segmentation with wrist-wrench measurements for inertial identification, while tactile methods jointly estimate and control extrinsic contact~\cite{kim2023tactile} or infer contact patches for placement~\cite{ota2024}. Li et al.~\cite{li2025differentiable} infer geometric parameters from contact-wrench residuals. EquiModel directly identifies a local tilt-to-moment relation whose root and curvature guide placement refinement. Hybrid position-force and impedance control~\cite{raibert1981,hogan1985} regulate physical interaction around a reference; here, the measured response also determines which pose the robot attempts next.

%% file: sec/3_method.tex
\section{Local Equilibrium Identification}
\label{sec:method}

\subsection{Problem and Hypothesis}

Consider an unfamiliar rigid object of unknown mass and fixed center of mass (COM), held securely above a horizontal table. The robot observes calibrated depth images, wrist wrenches compensated for the empty gripper, joint encoders, and finger positions. The objective is to transfer the object to the table and withdraw the gripper with low excess force and minimal post-release motion.

We hypothesize that identifying the local coupled support response near the geometric pose improves release quality; Section~\ref{sec:validation} tests the mechanisms behind this formulation.

\subsection{From Observations to a Feasible Support}
\label{sec:geometry}

\textbf{Joint geometric and gravitational observation.} We register depth views acquired during wrist rotations to form the tool-frame shell $\mathcal P=\{\boldsymbol p_j\}$. After empty-gripper compensation, static force $\boldsymbol f_i$ and torque $\boldsymbol\tau_i$ measured about the same tool-frame origin satisfy
\begin{equation}
 \boldsymbol\tau_i=\boldsymbol c\times\boldsymbol f_i,
 \qquad
 \hat{\boldsymbol c}=\arg\min_{\boldsymbol c}
 \sum_i\|-[\boldsymbol f_i]_\times\boldsymbol c-\boldsymbol\tau_i\|^2.
 \label{eq:com}
\end{equation}
Nonparallel gravity directions identify $\boldsymbol c$, with additional reachable tilts supplying missing excitation when needed. Static suspended force measurements estimate the object's weight $W$.

\textbf{Support selection.} For an outward support direction $\boldsymbol n$, we define the support function and its near-support point set as
\begin{equation}
 h(\boldsymbol n)=\max_{\boldsymbol p\in\mathcal P}\boldsymbol n^\top\boldsymbol p,
 \quad
 \mathcal C_\epsilon(\boldsymbol n)=
 \{\boldsymbol p\in\mathcal P:h(\boldsymbol n)-\boldsymbol n^\top\boldsymbol p\leq\epsilon\}.
 \label{eq:support}
\end{equation}
Feasible candidates must contain the projected COM within the tangent-plane convex hull of $\mathcal C_{\epsilon}(\boldsymbol n)$. We rank candidates by COM-to-boundary margin relative to COM height while checking table extent, finger clearance, reachability, and collision-free approach and withdrawal paths. Near-support points need not all bear load.

\subsection{Measuring the Response at Matched Load}
\label{sec:load}

The gripper approaches the selected support and gradually transfers weight while retaining the object. Let $(\boldsymbol f,\boldsymbol\tau)$ denote the world-frame wrist wrench, with upward holding force $f_z$. Under quasistatic balance, the table carries a normal load $N = W - f_z$. To isolate the normal-pressure moment from horizontal contact forces, let $\boldsymbol r_c$ run from the wrist origin to the estimated COM, $z_c$ be its world height, and $z_T$ be the table height. We compute
\begin{align}
 \boldsymbol f_s&=(-f_x,-f_y,0)^\top,\nonumber\\
 \boldsymbol m&=\boldsymbol\tau-\boldsymbol r_c\times\boldsymbol f
 +(0,0,z_T-z_c)^\top\times\boldsymbol f_s.
 \label{eq:moment}
\end{align}
Here, $\boldsymbol m$ is the holding moment required to oppose the normal-pressure moment under quasistatic balance. Projecting $\boldsymbol m$ onto two orthogonal horizontal tilt axes, given by the rows of $B \in \mathbb{R}^{2 \times 3}$, and normalizing by the measured normal load yields $\boldsymbol g=B\boldsymbol m/N$. This normalization gives $\|\boldsymbol g\|$ a direct geometric meaning: on a horizontal table, it equals the horizontal distance between the projected COM and the center of normal pressure. Because several separated contacts can produce the same center of pressure as a single contact, one compensated wrench locates only the line of action of the normal load. Tilting at a matched load reveals how that line moves.

Normalizing by $N$ removes the total load scale, yet does not make $\boldsymbol g$ invariant to weight transfer: when multiple regions touch the table, their load shares can still shift with $N$ even at a fixed tilt. Matching $N$ across probes suppresses such load-driven shifts, so measured changes in $\boldsymbol g$ reflect tilt more directly.

Unresolved support or disagreement with measured moments triggers closed-grasp probes. The gripper tilts about each axis in turn, returning to the starting pose after each feasible probe. A height adjustment brings the table load toward the same target, the estimated weight $W$, at each pose. During the hold, the encoder supplies the achieved tilt and the wrist supplies the mean moment and load. Each observation pairs that tilt with $\boldsymbol g=B\overline{\boldsymbol m}/\overline N$ for positive measured load $\overline N$.

\subsection{Fitting a Coupled Restoring Model}
\label{sec:fit}

Let $\boldsymbol x$ denote the two achieved tilt coordinates expressed on a common angular scale. Around the current achieved orientation $\boldsymbol x_0$, we fit
\begin{equation}
 \boldsymbol g(\boldsymbol x_0+\Delta\boldsymbol x)
 \approx\boldsymbol b+H\Delta\boldsymbol x,
 \qquad H=H^\top\in\R^{2\times2}.
 \label{eq:local}
\end{equation}
This symmetric model represents the gradient of a local quadratic potential for the nearby quasistatic response. Its off-diagonal coefficient $H_{12}$ measures cross-axis coupling. For a tilt $\Delta\boldsymbol x=(s,0)^\top$, the predicted change in normalized holding moment is $(H_{11}s, H_{12}s)^\top$. A correction along one axis can therefore disturb the balance already attained about the other, and the model uses both components to choose the next direction.

Using recent observations, we solve
\begin{equation}
 (\hat{\boldsymbol b},\hat H)=\arg\min_{\boldsymbol b,H=H^\top}
 \sum_i w_i\|\boldsymbol g_i-\boldsymbol b-H(\boldsymbol x_i-\boldsymbol x_0)\|^2,
 \label{eq:wls}
\end{equation}
where observations closer to $\boldsymbol x_0$ receive greater weight. Identifying $H$ requires tilt observations that span both axes. Even when the fit residual is small, limited variation in one direction can leave its curvature uncertain. We use the covariance of the fitted curvature coefficients to assess whether the observations establish a restoring response in both directions.

\subsection{Solving for Local Equilibrium and Finishing Placement}
\label{sec:solve}

Write $\hat{H} = V \operatorname{diag}(\lambda_j) V^\top$ and let $\boldsymbol g_0$ be the current measured imbalance. Because a direct Newton step can approach an unstable zero-moment pose if a curvature is negative, we instead choose a regularized descent direction
\begin{equation}
 \boldsymbol d=-V\operatorname{diag}\!\left(
 \frac{1}{\max(|\lambda_j|,\lambda_{\mathrm{floor}})}\right)V^\top\boldsymbol g_0,
 \label{eq:direction}
\end{equation}
where the positive curvature floor $\lambda_{\mathrm{floor}}$ bounds the response to weak curvature. We limit the step to the local search radius and shorten it until geometric and kinematic checks admit the motion. When the measured moment is small but the fitted curvature is negative, a probe along the least-restoring eigenvector measures the response in that direction.

Because a correction can alter which parts of the object bear load, the initial fit characterizes only the original support. Tilting a tool resting on its curved head, for instance, can bring its handle into contact. Updating the fit from the moment measured at the achieved tilt accounts for this newly loaded region without locating it in the depth image.

Each trial supplies a new tilt and holding moment. If the measured moments indicate an increase in the local potential beyond the fit uncertainty, the robot returns and reduces the search radius. A restoring sign change along a trial brackets a zero of the directional moment. The robot refines the pose within that bracket and checks the response about both axes again.

To decide whether further correction matters, we translate the model's predicted angular correction, $-\hat H^{-1}\boldsymbol g_0$, into travel of the observed shell. The shell displacement used to size the initial probes sets the spatial scale. Propagating the fit residual through the inverse curvature accounts for uncertainty in the correction. The solver retains the current pose when the remaining travel is small relative to the probe scale and the smallest fitted curvature is reliably positive. If the correction is small but the curvature remains uncertain, it probes along the least-restoring direction and refits. At a motion boundary or when the search budget is exhausted, it retains the last accepted pose.

After pose refinement, a clearance check reverts any correction that obstructs finger opening. The robot then completes weight transfer, opens the fingers, and withdraws along the checked path.

%% file: sec/4_experiments.tex
\section{Experiments}
\label{sec:exp}

To evaluate end-to-end placement and isolate the contributions of local equilibrium identification, we compare against five adapted baselines and run three ablations.

\input{fig/main_table}

\input{fig/outcome_results}

\subsection{Workcell and Common Evaluation}

Our MuJoCo~\cite{todorov2012mujoco} workcell comprises a Franka Panda, a parallel-jaw gripper, a horizontal table, an external depth camera, and a wrist force-torque interface. We evaluate 30 MolmoSpaces~\cite{kim2026molmospaces} objects spanning ten categories (three instances per category) that cover planar, curved, and separated supports. Two grasp locations and 15 wrist poses per grasp define 900 fixed starts shared by all methods. All solver parameters are fixed prior to evaluation, and none of the 30 objects or 900 starts are used for tuning.

To verify start feasibility, an independent reference trajectory completes placement and withdrawal on each start with peak excess force below $0.1\,\text{N}$ and post-release shell displacement below $0.1\,\text{mm}$, with reference actions withheld from all policies. Each object has its annotated mass and native COM. Policies have no access to simulator geometry, contact state, or inertial ground truth. All methods share the same sensor interfaces and retain their own observation processing and control.

\textbf{Baselines.} We evaluate each adapted baseline end to end, including initialization and execution. \emph{Static Robustness}~\cite{nadeau2025stable} uses the centroid of the observed reconstruction, \emph{Placeability}~\cite{wingender2026placeability} uses its point-cloud COM distribution, and \emph{Rigid Bodies to Rest}~\cite{baktash2025rest} uses the uniform-volume COM of the observed mesh. Our adaptation of \emph{Diff. Contact Dynamics}~\cite{li2025differentiable} uses a wrist-based COM estimate for geometric initialization before contact-feedback control. \emph{AnyPlace}~\cite{zhao2025} uses its released weights to predict placements from object and table point clouds. We preserve its ranking and orientations, align placement height to the observed table, and check robot feasibility.

\textbf{Metrics.} Completion requires physical release and withdrawal under the evaluator's execution checks. For table normal force $F_{T,z}$, upward hand support $F_{H,z}$, and weight $W$, the peak excess force over the entire attempt is
\begin{equation}
 I=\max_t\big[F_{T,z}(t)-\max(0,W-F_{H,z}(t))\big]_+.
 \label{eq:impact}
\end{equation}
Physical release $t_r$ marks the onset of sustained loss of finger contact after opening starts. For evaluator shell samples $\mathcal{Q}$ and world transform $T(t)$, post-release motion is
\begin{equation}
 D=\max_{t\in[t_r,t_r+0.5\,\mathrm{s}]}\max_{\boldsymbol q\in\mathcal Q}
 \|T(t)\boldsymbol q-T(t_r)\boldsymbol q\|_2,
 \label{eq:motion}
\end{equation}
which captures both translation and rotation. Completion spans all 900 starts. For each outcome, we retain every valid measurement---including those from failed attempts---and report the count alongside the mean. Main-table means weight objects and categories equally, whereas episode maxima reflect individual starts.

\subsection{Completion and Gentle Release}

EquiModel completes all 900 placements with a mean peak excess force of $0.134\,\text{N}$ and a mean shell displacement of $0.070\,\text{mm}$ (\cref{tab:main}).

Diff. Contact Dynamics, the strongest baseline by completion, finishes 816/900 starts with balanced means of $4.067\,\text{N}$ and $7.433\,\text{mm}$. Across all attempts, EquiModel's largest peak excess force is $0.896\,\text{N}$ on a drill, and its largest shell displacement in the first $0.5\,\text{s}$ after release is $0.797\,\text{mm}$ on a fork. \Cref{fig:outcomes} shows the empirical cumulative distributions and per-category mean displacements. Because the baselines have different subsets of valid measurements, we also perform a paired comparison below.

Moreover, separate averages can obscure trade-offs between the two outcomes: a slow approach can keep excess force low while the fingers still prevent rolling, whereas a hard landing can leave the object stable upon release. Comparing both outcomes on the same start therefore tests how often lower excess force and lower release motion coincide.

\input{fig/paired_outcome_table}

\textbf{Do force and motion improve on the same placement?} Across all ten categories, all six methods yield valid force and motion measurements on 644 shared starts (\cref{tab:paired-outcomes}). Relative to Diff. Contact Dynamics, EquiModel reduces peak excess force on 568 starts and shell displacement on 603, achieving both gains on 555. Among the 335 starts completed by all six methods, it improves both outcomes on 290 against this baseline. The two outcomes can still diverge on individual starts: against Rigid Bodies to Rest, EquiModel reduces post-release displacement on 610 of the 644 shared starts while recording a higher peak excess force on 156 of them, even though its peak excess force remains below $0.9\,\text{N}$ across all 900 starts (mean $0.134\,\text{N}$ versus $7.506\,\text{N}$).

\subsection{Ablation of Equilibrium Identification}
\label{sec:validation}

To isolate contact refinement, axis coupling, and repeated identification, three ablations retain the full method's initial observations, COM estimate, geometric target, and execution interfaces; all complete 900/900 placements (\cref{tab:ablation}).

\input{fig/ablation_table}

\textbf{Contact refinement reduces motion after geometric initialization.} Omitting contact-based pose refinement increases mean shell displacement from $0.070$ to $1.937\,\text{mm}$ and mean peak excess force from $0.134$ to $1.596\,\text{N}$. Refinement lowers displacement on 785 of 900 starts (with 60 unchanged and 55 higher, while keeping every start below $0.8\,\text{mm}$) and reduces all ten category means---for example, forks improve from $0.285$ to $0.227\,\text{mm}$, and hammers from $5.540$ to $0.044\,\text{mm}$ (90 starts each).

\textbf{Axis coupling suppresses worst-case release motion above $1\,\text{mm}$.} Independent axis fits omit the shared off-diagonal coefficient $H_{12}$. Although mean displacement rounds to $0.070\,\text{mm}$ in both variants (with $0.131$ versus $0.134\,\text{N}$ mean excess force), omitting coupling allows worst-case motion to exceed $3\,\text{mm}$: on two distinct starts of the same hammer, the only uncoupled displacements above $1\,\text{mm}$ ($3.002$ and $3.000\,\text{mm}$) drop to $0.049$ and $0.218\,\text{mm}$ with coupling (Fig.~\ref{fig:core-ablation}b).

\textbf{Repeated model-guided corrections reduce force and release motion.} Restricting refinement to a single model-guided correction raises mean shell displacement to $1.894\,\text{mm}$ and mean peak excess force to $1.438\,\text{N}$. Although both variants permit the first correction, incorporating subsequent measurements lowers displacement on 816 starts (with 60 unchanged and 24 higher, all remaining below $0.8\,\text{mm}$) and reduces mean displacement in every category (Fig.~\ref{fig:core-ablation}).

Starting from the same selected support, the unrefined, single-update, and full variants clarify where this gain arises. Allowing a single correction lowers mean disSplacement only modestly, from $1.937$ to $1.894\,\text{mm}$, whereas the main reduction, to $0.070\,\text{mm}$, occurs when the robot remeasures the support response at the new pose and acts on it.

\input{fig/core_ablation_plot}

%% file: fig/main_table.tex
\begin{table*}[t]
\centering
\small
\caption{Placement on 900 fixed starts. Means weight objects and categories equally and include measured failures. The last column gives separate counts of starts with force and motion measurements.}
\label{tab:main}
\setlength{\tabcolsep}{3.4pt}
\newcommand{\mainvalue}[1]{\makebox[3.2em][r]{#1}}
\begin{tabular}{@{}l@{\hspace{.8em}}lcccc@{}}
\toprule
\multicolumn{2}{@{}l}{Method} & Completed / 900 $\uparrow$ & Excess force (N) $\downarrow$ & Shell motion (mm) $\downarrow$ & Measured (force / motion)\\
\midrule
Static Robustness~\cite{nadeau2025stable} & {\footnotesize (T-RO 2025)} & 762 & \mainvalue{6.196} & \mainvalue{9.920} & 799 / 791\\
Diff. Contact Dynamics~\cite{li2025differentiable} & {\footnotesize (RA-L 2026)} & \underline{816} & \mainvalue{\underline{4.067}} & \mainvalue{\underline{7.433}} & 849 / 831\\
Placeability~\cite{wingender2026placeability} & {\footnotesize (IROS 2026)} & 667 & \mainvalue{28.852} & \mainvalue{114.305} & 840 / 839\\
Rigid Bodies to Rest~\cite{baktash2025rest} & {\footnotesize (SIGGRAPH 2025)} & 812 & \mainvalue{7.506} & \mainvalue{11.258} & 821 / 820\\
AnyPlace~\cite{zhao2025} & {\footnotesize (CoRL 2025)} & 641 & \mainvalue{30.801} & \mainvalue{123.496} & 879 / 879\\
\textbf{EquiModel} & \textbf{(Ours)} & \textbf{900} & \mainvalue{\textbf{0.134}} & \mainvalue{\textbf{0.070}} & 900 / 900\\
\bottomrule
\end{tabular}
\end{table*}

%% file: fig/outcome_results.tex
\begin{figure*}[t]
\centering
\includegraphics[trim=0 7bp 0 2bp,clip,width=.96\textwidth]{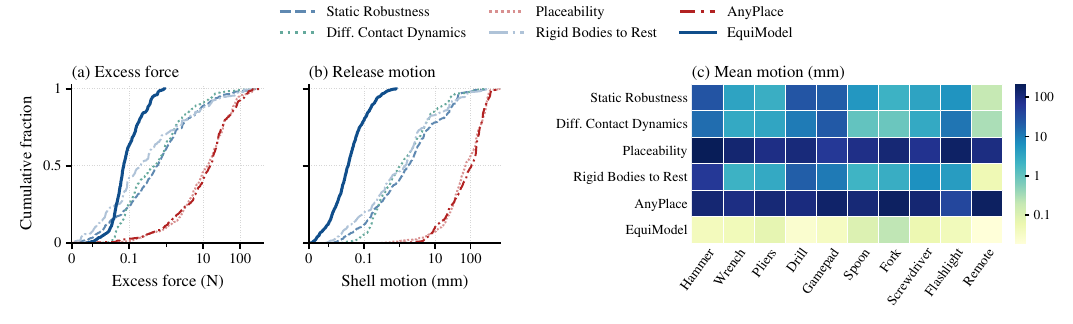}
\caption{\textbf{Placement outcomes across 900 fixed starts.} (a,b) Cumulative fractions use all valid measurements, including failed attempts (counts in \cref{tab:main}). The horizontal scales are linear up to 0.01 and logarithmic beyond. (c) Each cell shows mean shell motion for one method and category, weighted equally across objects as in the main table (90 attempted starts per cell). The logarithmic color scale runs from pale yellow for small displacements to dark blue for large ones.}
\label{fig:outcomes}
\end{figure*}

%% file: fig/paired_outcome_table.tex
\begin{table}[tbp]
\centering\small
\caption{Same-start comparisons with each baseline. Counts give the number of starts on which EquiModel records a strictly lower peak excess force ($I$), shell displacement ($D$), or both. Each column uses the same starts for all five comparisons.}
\label{tab:paired-outcomes}
\renewcommand{\arraystretch}{1.0}
\begin{tabular}{@{}lcccc@{}}\toprule
& \multicolumn{3}{c}{All six measured} & \multicolumn{1}{c@{}}{All six completed}\\
& \multicolumn{3}{c}{($n=644$)} & \multicolumn{1}{c@{}}{($n=335$)}\\
\cmidrule(lr){2-4}\cmidrule(l){5-5}
Baseline & $I$ & $D$ & Both & Both\\\midrule
Static Robustness & 499 & 615 & 497 & 254\\
Diff. Contact Dynamics & 568 & 603 & 555 & 290\\
Placeability & 640 & 644 & 640 & 331\\
Rigid Bodies to Rest & 456 & 610 & 454 & 232\\
AnyPlace & 624 & 644 & 624 & 324\\
\bottomrule\end{tabular}
\end{table}

%% file: fig/ablation_table.tex
\begin{table}[htbp]
\centering\small
\caption{Core-design ablations. Every variant completes all 900 starts, with valid force and motion measurements. Lower is better.}
\label{tab:ablation}
\renewcommand{\arraystretch}{1.0}
\begin{tabular}{lrrrr}
\toprule
 & \multicolumn{2}{c}{Excess force (N)} & \multicolumn{2}{c}{Shell motion (mm)}\\
Variant & Mean & Max & Mean & Max\\
\midrule
EquiModel (full) & 0.134 & 0.896 & 0.070 & 0.797 \\
No contact refinement & 1.596 & 53.788 & 1.937 & 31.891 \\
Independent tilt axes & 0.131 & 0.896 & 0.070 & 3.002 \\
Single model update & 1.438 & 50.666 & 1.894 & 32.106 \\
\bottomrule
\end{tabular}
\end{table}

%% file: fig/core_ablation_plot.tex
\begin{figure}[tbp]
\centering
\includegraphics[trim=0 13bp 0 4bp,clip,width=\linewidth]{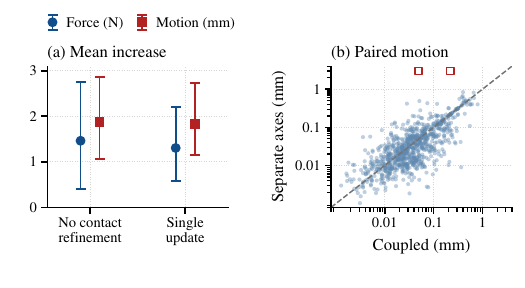}
\caption{\textbf{Mean and paired effects of removing core designs.} (a) Mean increases over the full method, with 95\% object-cluster bootstrap intervals (900 pairs across 30 objects). (b) Each point pairs the same start with and without axis coupling. Above the diagonal, separate axes yield more motion. The two squares mark the only uncoupled displacements above 1 mm.}
\label{fig:core-ablation}
\end{figure}

%% file: sec/5_conclusion.tex
\section{Conclusion}

EquiModel combines perceived geometry, estimated COM, and matched-load contact feedback to refine the release pose. Its symmetric, coupled model identifies the local tilt-to-moment response and uses each correction to guide the next. Across 900 fixed simulation starts, the robot completed every placement and kept shell displacement below $1\,\text{mm}$ in the first half-second after release. Compared with no contact refinement or a single correction, repeated model-guided corrections reduced mean peak excess force overall and mean release motion in all ten object categories, while cross-axis coupling eliminated all release displacements above $1\,\text{mm}$ observed with independent axis fits. Extending this closed-loop identification to physical hardware is the primary next step.